\documentclass[letterpaper, 10 pt, conference]{ieeeconf}  

\IEEEoverridecommandlockouts                              

\usepackage[T1]{fontenc}
\usepackage[utf8]{inputenc}
\usepackage{microtype}
\usepackage{url}
\usepackage{booktabs}
\usepackage{amsmath,amssymb,amsfonts}
\usepackage{mathtools}
\let\labelindent\relax
\usepackage{enumitem}
\usepackage{xcolor}
\usepackage{hyperref}
\usepackage{graphicx}
\usepackage{multirow}
\usepackage{siunitx}
\usepackage{subcaption}
\usepackage{pifont}
\newcommand{\xmark}{\ding{55}}

\title{\LARGE \bf
UAVLM: A Large-Scale Rule-Augmented UAV Vision-Language Dataset and Edge-Deployable Model Family
}

\author{Ahmed Elhagry, Salwa K. Al Khatib, Abdalla Swikir%
}

\begin{document}

\maketitle
\thispagestyle{empty}
\pagestyle{empty}

\begin{abstract}
Reliable UAV vision-language systems must ground small objects, obey machine-checkable output grammars, and run within on-board compute limits. We present \textbf{UAVLM}, a rule-augmented dataset and edge-deployable model family that harmonizes VisDrone, UAVDT, and UA-DETRAC into 189K conversations and 1.1M QA turns across six grounded tasks. Deterministic geometry, ontology, and policy checks constrain model-generated supervision so that every released reference is machine-verified, while symmetric cross-model judging, calibration and agreement diagnostics, a twelve-model compact-judge stress test, and a stratified human audit expose failures a single aggregate score would hide. On a held-out, image-disjoint split, rule augmentation yields double-digit gains in both mean judge score and structural pass and cuts judge-parser failures roughly fourfold in both judge directions, leaving residual error perceptual rather than syntactic. Fine-tuning three sub-5B backbones into the \textbf{UAVLM-Edge} family adds a further $\sim$20 points over their zero-shot checkpoints, and quantized deployment on a 16GB Jetson Xavier NX shows no variant dominating quality, latency, and memory at once. UAVLM gives a reproducible path from auditable dataset construction to measured on-board UAV VLM deployment.
\end{abstract}
\section{INTRODUCTION}
Unmanned aerial vehicles (UAVs) increasingly rely on multimodal perception for traffic monitoring, urban safety, and autonomous navigation. Vision-language models (VLMs) provide a natural interface to UAV imagery, but protocols inherited from natural-image VQA and captioning overlook UAV-specific failure modes. Small, long-tailed objects and changing viewpoints demand grounded boxes, counts, and constrained attributes; fluent answers can still contain invalid boxes, unsupported labels, or incomplete inventories.

We address dataset construction, evaluation, and deployment jointly with \textbf{UAVLM}, a rule-augmented dataset and edge-deployable model family. UAVLM harmonizes VisDrone, UAVDT, and UA-DETRAC under one ontology and converts each image into a six-turn conversation whose task tokens-\texttt{[identify]}, \texttt{[refer]}, \texttt{[grounding]}, \texttt{[classify]}, \texttt{[count]}, \texttt{[general]}-are instantiated from annotations and bounded color, distance, location, and status attributes, with deterministic validation constraining large-model generation. Figure~\ref{fig:instruction_examples} shows the six modes: \texttt{[refer]} requires normalized, parseable boxes, \texttt{[classify]} uses bounded object- and scene-level labels, and \texttt{[grounding]} must agree with object tuples. We then adapt Qwen3-VL 4B, Ministral 3 3B, and Gemma 4 E4B into three UAVLM-Edge variants, quantize them, and profile them on a 16GB NVIDIA Jetson Xavier NX, assessing reliability through deterministic normalization, symmetric judging by two open VLM families, a compact-judge stress panel, human audits, and on-device profiling. Our contributions are:

\begin{figure}[!b]
  \centering
  \includegraphics[width=\columnwidth]{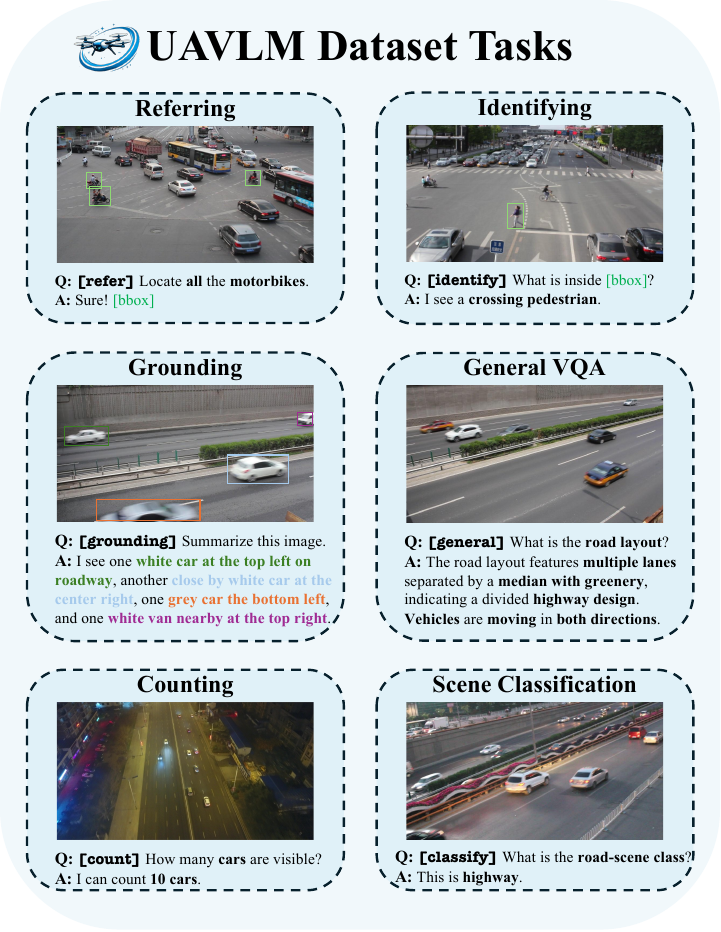}
  \caption{\textbf{UAVLM's six benchmark tasks} spanning spatial, localization, and semantic reasoning.}
  \label{fig:instruction_examples}
\end{figure}

\begin{itemize}[left=0pt]
\item \textbf{A specification-complete UAV vision-language dataset at scale}: 189K conversations and 1.1M QA turns across six tasks, with grounded outputs and object/scene attributes.
\item \textbf{Hybrid construction}: model-based instruction synthesis coupled with deterministic geometry, ontology, and policy rules, yielding machine-checkable supervision that improves judge scores by 12.8 points and structural pass by 10.9 points.
\item \textbf{Reliability-aware evaluation}: task metrics, symmetric cross-judge scores, parser sensitivity, calibration, agreement, a 12-model compact-judge stress test, and a stratified audit.
\item \textbf{UAVLM-Edge model family}: three low-rank-adapted, quantized sub-5B VLMs that gain 19.0-21.7 points over their zero-shot base checkpoints and are profiled end-to-end on a Jetson Xavier NX.
\end{itemize}
\begin{figure*}[htp]
    \centering
    \includegraphics[width=\linewidth]{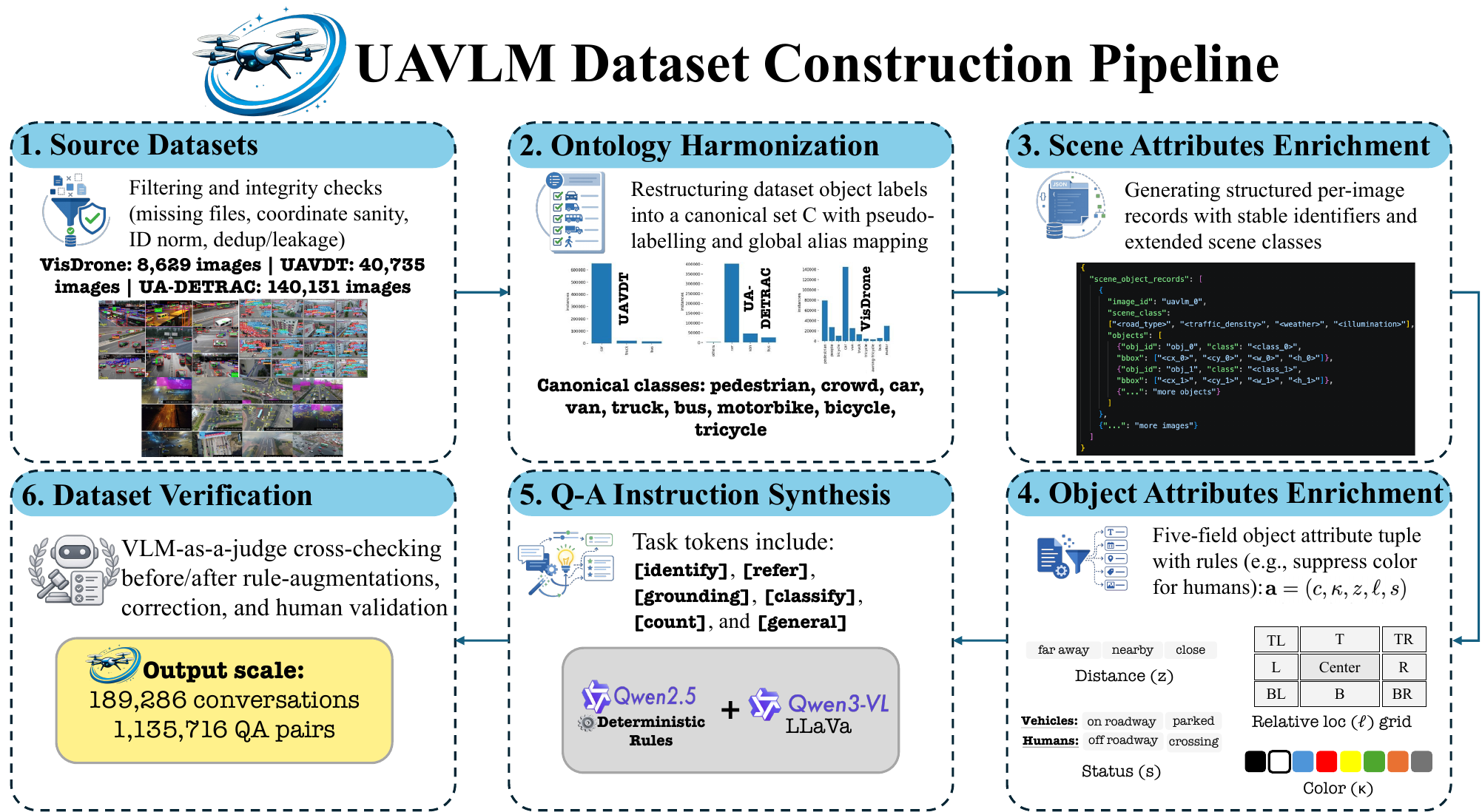}
    \caption{\textbf{UAVLM construction pipeline:} source integration and ontology harmonization, object/scene attribute enrichment, six-task instruction synthesis, deterministic validation, and VLM/human evaluation.}
    \label{fig:end_to_end_pipeline}
\end{figure*}

\section{RELATED WORK}
\paragraph{UAV perception datasets and vision-language benchmarks.}
VisDrone, UAVDT, and UA-DETRAC provide large-scale annotated UAV imagery, principally for detection and tracking~\cite{visdrone2021,uavdt2018,uadetrac2020}; UAVLM harmonizes these three corpora into multi-turn instruction supervision with explicit output grammars, yielding 189K conversations and 1.1M turns of low- and medium-altitude imagery under strong photometric and geometric shift.
Among UAV vision-language efforts, UAVBench~\cite{uavbench2026} pairs real low-altitude imagery with broad MLLM benchmarking and large-scale fine-tuning, but scores open- and closed-source models on accuracy alone, without deterministic construction rules or judge diagnostics; SpatialSky-Bench~\cite{skyready2025} isolates navigation-oriented spatial sub-skills and likewise reports accuracy without a machine-checkable output grammar; RefDrone~\cite{refdrone2025} contributes high-quality multi- and no-target referring annotations but covers a single task, leaving counting, classification, and VQA unaddressed; and navigation systems such as UAV-VLA~\cite{uavvla} target mission execution rather than perception supervision. Broad UAV instruction benchmarks thus omit deterministic rules and reliability diagnostics, while focused reasoning or referring benchmarks lack unified multi-task supervision. UAVLM combines these axes: multi-source scale with structured supervision, reliability-aware reporting (IoU, METEOR, accuracy, exact match and relative error, structural pass, parser failure, calibration and agreement, a 12-model compact-judge panel, and a stratified human audit), and an edge-deployable tuned family, complementing rather than replacing end-to-end flight control.

\paragraph{UAV-specific data regime and instruction-following VLMs.}
Remote-sensing VLM benchmarks emphasize overhead scene understanding or static grounding~\cite{vlm_remote_sensing,geochat,rsvg}; UAV-VL-R1~\cite{uavvlr1} adapts reasoning efficiently but is evaluated zero-shot on HRVQA-VL, a 50K remote-sensing VQA set that is not UAV-native, and reports few reliability diagnostics, while AutoFly~\cite{autofly} targets autonomous VLA navigation. UAVLM instead targets lower-altitude variation in scale, viewpoint, occlusion, and illumination, spanning category, color, distance, location, and status under one ontology with machine-checkable dense counting, referring, and grounding. Modern VLMs support language-conditioned reasoning and benchmark generation/judging~\cite{blip2,yang2025qwen3technicalreport}, but general suites such as MMBench, MMMU, and SEED-Bench~\cite{mmbench,mmmu,seedbench} lack UAV-specific geometry, ontology, and parser-validity constraints. Because score gains can mask calibration and evaluation fragility~\cite{changpinyo2024vibe}, we pair VLM judging with parser and agreement diagnostics and use compact VLMs (0.25B-8B) only to stress-test judge stability~\cite{smolvlm,phi35vision,liu2023llava,chen2024internvl}.
\section{DATASET CONSTRUCTION PIPELINE}

Figure~\ref{fig:end_to_end_pipeline} summarizes the end-to-end pipeline: corpus curation, canonical attribute enrichment, multi-task instruction synthesis, and rule-augmented validation.

\subsection{Dataset Collection}
The source pool combines VisDrone (8,629 images), UAVDT (40,735), and UA-DETRAC (140,131), whose taxonomies differ. We retain original resolutions and boxes while standardizing metadata, identifiers, and coordinates, so each image becomes a record with provenance, canonical boxes and labels, and derived attributes supporting deterministic cross-turn references. Inclusion requires (i) diverse real UAV viewpoints and distortions, (ii) annotations convertible to grounded supervision, and (iii) terms permitting benchmark research and release of derived metadata. Records with missing images, invalid boxes, or unresolved duplicates are filtered, and integrity and leakage checks precede generation and judging. Raw imagery stays with the source providers under their research terms; the release supplies canonical object lists, attributes, 189,286 checksummed JSONL conversations, deterministic split/shard manifests keyed by record hashes, a construction script, and an image-free test suite for the rules, conversation builder, and metrics.

\subsection{Label Cleaning and Harmonization}
We map all labels into a canonical UAV ontology $\mathcal{C}=$\{pedestrian, crowd, bicycle, car, van, truck, tricycle, bus, motorbike\}. Every class mention in generated or judged text is normalized into this set (or a fallback token when unsupported), collapsing dataset-specific synonyms into nine classes; the same alias map is applied at evaluation time for robustness to plural forms and paraphrases. For classes missing in UAVDT and UA-DETRAC, pseudo-label completion uses an open-vocabulary detector adapted to VisDrone-compatible categories, followed by manual spot correction.

\begin{table}[t]
\centering
\caption{Extracted/Enriched object attributes used for instruction synthesis and QA generation.}
\label{tab:attributes}
\setlength{\tabcolsep}{3pt}
\renewcommand{\arraystretch}{0.8}
\begin{tabular}{llp{0.5\linewidth}}
\toprule
\textbf{ID} & \textbf{Attribute} & \textbf{Example} \\
\midrule
a1 & category & car, van, pedestrian \\
a2 & color & grey, white, black \\
a3 & distance band & far away, nearby, close by \\
a4 & relative location & left, center, bottom right \\
\multirow{2}{*}{a5} & \multirow{2}{*}{object status} & parked (vehicle) \\
                    &                                  & crossing road (human) \\
\bottomrule
\vspace{-5mm}
\end{tabular}
\end{table}

\subsection{Textual Attribute Extraction}
Each object becomes $\mathbf{a}=(c,\kappa,z,\ell,s)$: category, color, distance band, relative location, and status, which drive prompts and rules (Table~\ref{tab:attributes}).

\paragraph{Distance band, location, and status.}
Distance is normalized to \textit{far away}, \textit{nearby}, or \textit{close by} by thresholding box-area fraction; box centers determine a 3$\times$3 relative-location grid. A ConvNeXT~\cite{convnext} tiny classifier (5k fine-tuning, 1k validation samples) initializes vehicle (\textit{on roadway}, \textit{parked}) and human (\textit{off roadway}, \textit{crossing road}) states; predictions below the validation-tuned confidence threshold are dropped rather than guessed, so status is absent instead of wrong.

\paragraph{Scene classification attributes.}
We assign one image-level scene label per conversation from \textit{road type} (intersection, highway, local street, parking area, toll gate, non-road area), \textit{traffic density} (low/medium/high), \textit{weather} (clear/rainy/foggy), or \textit{illumination} (daytime/dawn-dusk/nighttime), initialized by the same ConvNeXT tiny recipe and mapped to this bounded class set by deterministic normalization.

\paragraph{Color attribution and correction.}
Color is the least reliable attribute to obtain zero-shot, so we benchmark five alternatives before committing (Table~\ref{tab:color_attr_accuracy}). A ConvNeXT tiny classifier reaches 90.70\% accuracy, well ahead of the best zero-shot option (CLIP, 64.63\%), and prompt phrasing alone moves CLIP by 3.8 points. Post-generation rules canonicalize color mentions to the bounded palette, and disagreement between the two generators on the same tuple is logged as a per-attribute reliability signal rather than silently resolved.
\begin{table}[t]
\centering
\scriptsize
\setlength{\tabcolsep}{10pt}
\renewcommand{\arraystretch}{0.95}
\caption{\textbf{Color-attribute classifiers}, scored on a 1k annotated validation set;
supervised rows train on a disjoint 5k set. Zero-shot prompts are ``a \{close-up photo of$\mid$cropped
image of\} a [color] vehicle''. Accuracy/macro-F1 in \%.}
\label{tab:color_attr_accuracy}
\begin{tabular}{@{}llrr@{}}
\toprule
\textbf{Model} & \textbf{Prompt} & \textbf{Acc.} & \textbf{F1} \\
\midrule
CLIP~\cite{clip} & close-up & 60.80 & 47.09 \\
CLIP~\cite{clip} & cropped & 64.63 & 48.54 \\
BLIP~\cite{blip} & close-up & 27.89 & 5.45 \\
BLIP~\cite{blip} & cropped & 28.89 & 9.05 \\
KMeans (HSV) & -- & 37.70 & 23.89 \\
\midrule
ResNet50~\cite{resnet} & supervised & 81.58 & 77.08 \\
Swin-T~\cite{swint} & supervised & 85.33 & 78.50 \\
ConvNeXT-T~\cite{convnext} & supervised & \textbf{90.70} & \textbf{78.90} \\
\bottomrule
\vspace{-5mm}
\end{tabular}
\end{table}

\subsection{Task Suite and Prompt Engineering}
For image $I_i$ with prompts $x_{it}$, task tokens $\tau_{it}\in\mathcal{T}$, and targets $y_{it}$, a conversation is $e_i=(I_i,\{(x_{it},\tau_{it},y_{it})\}_{t=1}^{6})$, where $\mathcal{T}$ contains \texttt{identify}, \texttt{refer}, \texttt{grounding}, \texttt{classify}, \texttt{count}, and \texttt{general}, predicting class, YOLO boxes, grounded attributes, bounded object/scene labels, integer counts, and free-form grounded answers. Evaluation is bi-objective in $f_{\rm sem}(\hat y,y)$ and $f_{\rm str}(\hat y)$, instantiated respectively as the per-task metrics and the structural-pass rate of Section~\ref{sec:experiments}, so semantic correctness and machine-checkable validity stay separately observable rather than collapsing into one score. Fixed templates instantiate all six turns from attribute tuples, yielding 1,135,716 instructions in 189,286 conversations.

\subsection{Q-A Generation with Rule-Augmented Normalization}\label{sec:qa_generation}
Early VLM-only generation produced hallucinations and inconsistent QA labels, so generation and validation are separated. Qwen2.5-VL-32B verbalizes each attribute tuple, every response passes the deterministic checks below, and the post-check text is what the release ships as the reference $y_{it}$: no un-validated model output enters the corpus. Qwen3-VL-30B and LLaVA-34B independently regenerate the same turns, supplying the paraphrase diversity behind the cross-model consistency signal and, at evaluation time, acting as the two judges. The engine grounds answers in the annotated location, distance, class, color-policy, and status fields and handles counting, presence, and spatial logic, so the language models verbalize structured inputs without being able to relax factual constraints.

Rule augmentation targets invalid geometry, ontology violations, forbidden attributes, and incomplete grounding. For a YOLO box $\mathbf b=(c_x,c_y,w,h)$, raw vocabulary $\mathcal V_{\rm raw}$, and required entity inventory $\mathcal I$, the core checks are
\begin{equation}
\begin{aligned}
V_{\rm box}(\mathbf b)&=\mathbb I[c_x,c_y\!\in[0,1]]\,\mathbb I[w,h\!\in(0,1]],\\
\phi_{\rm alias}&:\mathcal V_{\rm raw}\rightarrow\mathcal C\cup\{\text{object}\},\\
c\!\in\!\mathcal C_{\rm person}&\Rightarrow \kappa=z=\varnothing,\\
q&=\min(2,\lfloor3c_x\rfloor),\quad r=\min(2,\lfloor3c_y\rfloor),\\
V_{\rm inv}(\hat y)&=\mathbb I[\mathcal I\subseteq M(\hat y)].
\end{aligned}
\label{eq:rule_checks}
\end{equation}
Here $M(\hat y)$ is the normalized entity-mention set, $\mathcal C_{\rm person}=\{\text{pedestrian,crowd}\}$, and $(r,q)\in\{0,1,2\}^2$ indexes the 3$\times$3 location grid. Parsing enforces \texttt{<delim>}-separated boxes; aliases map into $\mathcal C$; person color/distance fields are suppressed because they are not reliably recoverable at UAV scale. Violations are repaired in place where the correction is unique (clipping boxes, rewriting aliases, deleting forbidden attributes) and, where it is not, the turn is regenerated up to three times; turns still failing $V_{\rm inv}$ are retained but flagged \texttt{incomplete} and excluded from grounding-completeness scoring, which is why grounding retains the highest residual error rate.

Writing $\Omega(y)=\sum_{v}\mathbb I[\text{check }v\text{ violated}]$ over the checks in Eq.~\eqref{eq:rule_checks}, the pipeline is a hard-constrained decoding surrogate,
\begin{equation}
\tilde y=\arg\max_{y\in\mathcal Y}\big[\log p_\theta(y\mid x,I)-\lambda\Omega(y)\big],\quad \lambda\!\rightarrow\!\infty,
\label{eq:constrained_correction}
\end{equation}
so admissible outputs are exactly those with $\Omega(y)=0$: deterministic repair plus bounded regeneration approximates this argmax without retraining the generator.

\subsection{Human Verification}
Validation has three stages: data checks (schema, paths, split leakage), structural checks (task grammar, label bounds), and semantic checks (VLM judging and targeted audits). On top of these automatic gates, three trained annotators audited a stratified random sample of 1{,}136 QA turns ($\approx$1\% of the evaluation split) balanced over all six tasks, three sources, frequency tiers, and long-tail classes; each turn was scored by two annotators against a written rubric, with disagreements adjudicated by the third (pairwise $\kappa=0.79$). Error rates are 2.3\% for ontology correctness, 1.5\% for box syntax, 2.1\% for judge parsing, 6.8\% for grounding completeness, and 7.4\% for count correctness. The two largest residual error modes-grounding completeness and dense counting-are exactly the tasks on which automatic metrics are weakest (Table~\ref{tab:task_metrics_full}), so the audit corroborates the automatic protocol.
\section{DATASET STATISTICS}\label{sec:dataset_stats}

\subsection{Image Statistics and UAV Challenge Axes}
\begin{figure*}[t]
  \centering
  \small
  \includegraphics[width=0.8\linewidth]{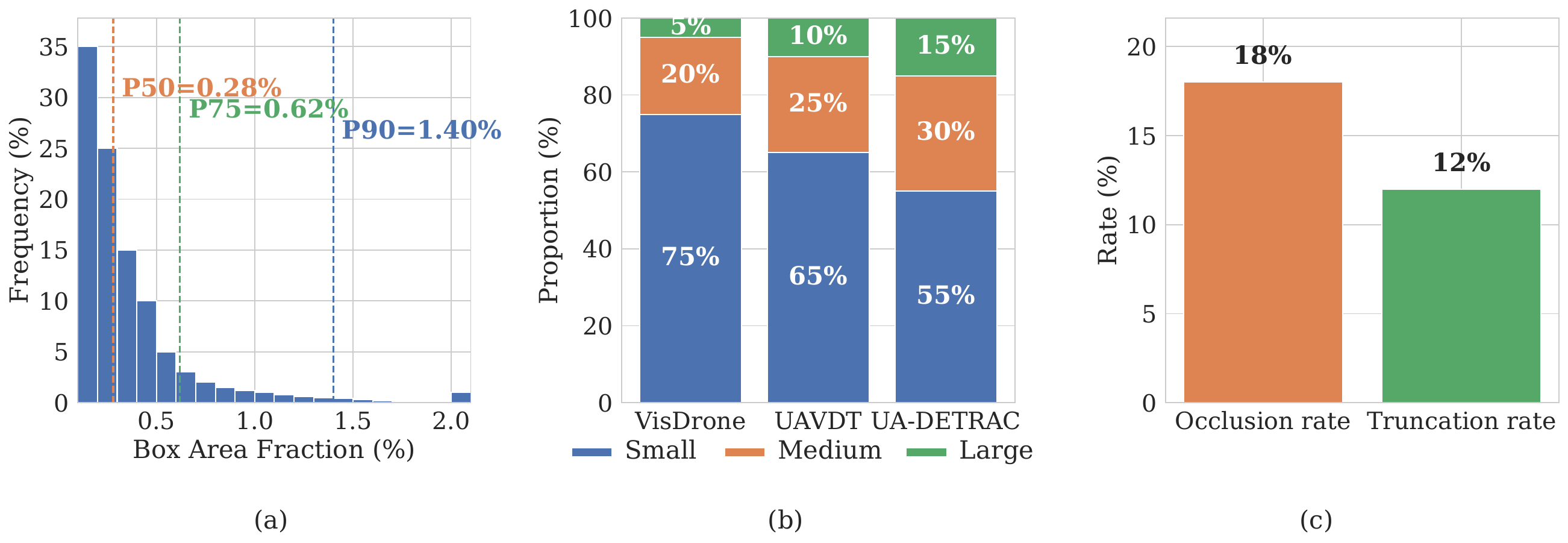}
  \caption{\textbf{UAV challenge diagnostics:} (a) box-area fractions (70\% below 0.5\% image area), (b) source-wise sizes, and (c) occlusion/truncation.}
  \label{fig:small_object_regime}
\end{figure*}

After filtering and harmonization the dataset contains 189,286 images/conversations, dominated by UA-DETRAC (140,131) over UAVDT (40,735) and VisDrone (8,629). Figure~\ref{fig:small_object_regime} quantifies the geometric regime: 70\% of boxes cover less than 0.5\% of the image, 55-75\% of instances are small in every source, and 18\%/12\% are occluded/truncated. Instance-level class priors are long-tailed (Table~\ref{tab:dataset_representation_stats}, ``Inst.\%''), with cars and pedestrians accounting for 75\% of annotated objects and the five rarest classes for under 15\%. Class imbalance, altitude and viewpoint shift, weather and illumination change, small objects, and occlusion are therefore the dominant challenge axes.

\subsection{Questions-Answers Statistics}
By construction, each conversation contains exactly one turn for each of the six task tokens, so the task prior is uniform and the standardized release contains 1,135,716 QA turns. Each turn is generated from a fixed template family conditioned on the per-image object list and attributes, which makes the instruction volume and difficulty comparable across sources. Table~\ref{tab:dataset_representation_stats} reports the resulting supervision distribution.

Two properties deserve emphasis because they shape the results in Section~\ref{sec:experiments}. First, the attribute priors are strongly skewed: 88.9\% of referents are on-roadway, 80.1\% fall in the \textit{close by} band, and 51.9\% sit in a bottom-row location cell, so a model can score well on marginal accuracy while failing on the tail; we therefore report per-task metrics and structural pass separately rather than a single aggregate. Second, the referent distribution differs sharply from the instance-level class priors: pedestrians are 32\% of annotated instances but only 1.6\% of selected referents (Table~\ref{tab:dataset_representation_stats}). This follows deliberately from Eq.~\eqref{eq:rule_checks}-person classes have color and distance suppressed and are usually densely packed, so they rarely admit a unique, machine-checkable referring expression. Person instances remain fully present in the \texttt{[count]}, \texttt{[grounding]}, and \texttt{[general]} turns, but their under-representation in \texttt{[refer]} is a known limitation of the current referent-selection policy.

\begin{table*}[t]
\centering
\caption{\textbf{Distribution of UAVLM supervision signals} over the 189{,}286 conversations. Task turns are
uniform by construction (189{,}286 each) and omitted. Every block below is per conversation, over the
\emph{referent} object or scene attribute selected for instruction synthesis; ``Inst.\%'' is the contrasting
prior over \emph{all} annotated instances. Percentages are relative to the block total and may not sum to 100
due to rounding.}
\label{tab:dataset_representation_stats}
\tiny
\setlength{\tabcolsep}{3pt}
\renewcommand{\arraystretch}{1.0}

\resizebox{0.8\textwidth}{!}{%
\begin{tabular}{@{}lrr@{\hskip 14pt}lrr@{\hskip 14pt}lrr@{}}
\toprule
\multicolumn{3}{c}{\textbf{Referent status}} &
\multicolumn{3}{c}{\textbf{Referent distance}} &
\multicolumn{3}{c}{\textbf{Scene-classification target}} \\
\cmidrule(lr){1-3}\cmidrule(lr){4-6}\cmidrule(l){7-9}
Value & Count & \% & Value & Count & \% & Value & Count & \% \\
\midrule
on roadway    & 168{,}220 & 88.87 & close by & 151{,}689 & 80.14 & weather      & 95{,}013 & 50.20 \\
parked        & 17{,}471  & 9.23  & nearby   & 36{,}730  & 19.40 & illumination & 68{,}463 & 36.17 \\
crossing road & 3{,}086   & 1.63  & far away & 867       & 0.46  & traffic density & 14{,}857 & 7.85 \\
off roadway   & 509       & 0.27  &          &           &       & road type    & 10{,}953 & 5.79 \\
\bottomrule
\end{tabular}%
}

\vspace{3pt}

\resizebox{0.8\textwidth}{!}{%
\begin{tabular}{@{}lrrr@{\hskip 12pt}lrr@{\hskip 12pt}lrr@{}}
\toprule
\multicolumn{4}{c}{\textbf{Category} ($N{=}189{,}286$ referents)} &
\multicolumn{3}{c}{\textbf{Referent color} ($N{=}189{,}286$)} &
\multicolumn{3}{c}{\textbf{Referent 3$\times$3 location cell} ($N{=}189{,}286$)} \\
\cmidrule(lr){1-4}\cmidrule(lr){5-7}\cmidrule(l){8-10}
Value & Count & \% & Inst.\% & Value & Count & \% & Value & Count & \% \\
\midrule
car        & 133{,}136 & 70.34 & 43 & white  & 65{,}399 & 34.55 & bottom       & 37{,}951 & 20.05 \\
truck      & 22{,}946  & 12.12 & 3  & black  & 49{,}197 & 25.99 & bottom right & 32{,}179 & 17.00 \\
van        & 14{,}230  & 7.52  & 4  & grey   & 25{,}002 & 13.21 & center       & 29{,}472 & 15.57 \\
bus        & 13{,}479  & 7.12  & 1  & blue   & 19{,}894 & 10.51 & bottom left  & 28{,}052 & 14.82 \\
pedestrian & 3{,}105   & 1.64  & 32 & red    & 16{,}318 & 8.62  & right        & 23{,}528 & 12.43 \\
tricycle   & 875       & 0.46  & 1  & green  & 6{,}625  & 3.50  & left         & 20{,}140 & 10.64 \\
motorbike  & 640       & 0.34  & 6  & none (person; suppressed) & 3{,}086 & 1.63 & top & 6{,}947 & 3.67 \\
crowd      & 479       & 0.25  & 8  & yellow & 1{,}684  & 0.89  & top right    & 5{,}963  & 3.15 \\
bicycle    & 252       & 0.13  & 2  & orange & 1{,}571  & 0.83  & top left     & 5{,}054  & 2.67 \\
unresolved & 144       & 0.08  & -- & other  & 510      & 0.27  &              &          &      \\
\bottomrule
\end{tabular}%
}

\end{table*}
\section{UAVLM MODEL FAMILY}
\subsection{Base Models and Multimodal Adaptation}
UAVLM-Edge adapts three sub-5B backbones sized for on-board rather than data-center inference: natively multimodal Qwen3-VL 4B~\cite{yang2025qwen3technicalreport}; edge-oriented Ministral 3 3B~\cite{ministral3}, which connects a frozen SigLIP2~\cite{siglip2} encoder through a trainable two-layer MLP projector; and Gemma 4 E4B~\cite{gemma4}, whose MatFormer and PLE caching expose an effective 4B operating point~\cite{gemma3technicalreport}. All three expose a common image-plus-instruction interface compatible with UAVLM's task tokens (Table~\ref{tab:model_family}).

\subsection{Fine-Tuning Protocol}
Each backbone is fine-tuned on a stratified 60,000-conversation (360K QA-turn, $\approx$32\% of the corpus) training-split subset, drawn with the same task/source/class-frequency stratification used for human-verification sampling, for 3 epochs. All model-quality results use a fixed held-out split $\mathcal{D}_{\rm test}$ of 18,929 conversations (113,574 QA turns, 10\% of the corpus) with image-level separation $\mathcal I_{\rm train}\cap\mathcal I_{\rm test}=\varnothing$; edge profiling uses a fixed 1,000-conversation deployment subset drawn from $\mathcal{D}_{\rm test}$. We use LoRA~\cite{hu2022lora} for the Qwen- and Gemma-derived variants ($r$=16, $\alpha$=32, attention+MLP projections) and QLoRA~\cite{dettmers2023qlora} for the Ministral-derived variant (4-bit NF4 base, same rank/alpha, adapter+projector in full precision); Table~\ref{tab:model_family} summarizes trainable-parameter fractions. Rule-augmented references (Section~\ref{sec:qa_generation}) serve directly as supervision targets, so the models inherit UAVLM's output grammar rather than being post-processed into it.
\begin{table}[t]
\centering
\scriptsize
\setlength{\tabcolsep}{5pt}
\caption{\textbf{UAVLM-Edge backbones and adaptation.} All variants use the same stratified 60K-conversation
(360K-turn) training subset, three epochs, and identical task templates.}
\label{tab:model_family}
\begin{tabular}{@{}p{0.20\linewidth}p{0.095\linewidth}p{0.265\linewidth}p{0.30\linewidth}@{}}
\toprule
\textbf{Model} & \textbf{Params} & \textbf{Vision path} & \textbf{Adaptation} \\
\midrule
\textbf{UAVLM-Edge1}\\Qwen3-VL 4B~\cite{yang2025qwen3technicalreport} & 4.0B & native ViT encoder & LoRA~\cite{hu2022lora} ($r$=16, $\alpha$=32), 1.8\% trainable \\
\textbf{UAVLM-Edge2}\\Ministral 3 3B~\cite{ministral3} & 3.0B + 0.4B & frozen SigLIP2~\cite{siglip2} + trained MLP projector & QLoRA~\cite{dettmers2023qlora} (4-bit NF4, $r$=16, $\alpha$=32) + full projector, 2.4\% trainable \\
\textbf{UAVLM-Edge3}\\Gemma 4 E4B~\cite{gemma4} & 4.0B (eff.) & native MatFormer/PLE encoder~\cite{gemma3technicalreport} & LoRA~\cite{hu2022lora} ($r$=16, $\alpha$=32), 2.1\% trainable \\
\bottomrule
\end{tabular}
\end{table}

\subsection{Quantization for Edge Deployment}
After fine-tuning we merge the adapters into the base backbones-avoiding adapter-dispatch overhead-and export GGUF checkpoints: Q4\_K\_M language weights for the Qwen- and Ministral-derived configurations, Q4\_0 for the Gemma-derived one, with Q8\_0, BF16, and Q8\_0 multimodal projectors respectively.
\section{EXPERIMENTS}\label{sec:experiments}
We evaluate UAVLM under a fixed protocol (task templates, normalization, and symmetric cross-judging), asking: (i) what task accuracy and structural pass are achieved, (ii) how much rule augmentation and judge choice affect the results, and (iii) whether the fine-tuned family is practical on edge hardware.

\subsection{Implementation Details}
\paragraph{Models.}\label{sec:impl_models}
We use two representative open VLM families as both generator and judge: \texttt{Qwen/Qwen3-VL-30B-A3B-Instruct}~\cite{yang2025qwen3technicalreport} and \texttt{llava-hf/llava-v1.6-34b-hf}~\cite{liu2023llava}. All comparisons hold inference-time protocol constant: identical task templates, fixed normalization specifications, and symmetric cross-judging between the two families. The compact-judge panel is twelve instruction-tuned VLMs spanning 0.25B-8B parameters across four families: SmolVLM-256M/-500M/-2.2B~\cite{smolvlm}; Phi-3.5-Vision-4.2B~\cite{phi35vision}; LLaVA-OneVision-0.5B, LLaVA-1.5-7B, LLaVA-1.6-Vicuna-7B, LLaVA-1.6-Mistral-7B~\cite{liu2023llava}; and InternVL2-1B/-2B/-4B/-8B~\cite{chen2024internvl}. Each panel member receives the identical judging prompt, rubric, and parser as the 30B judges, so score differences reflect judge capacity rather than protocol.

\paragraph{Evaluation framework and reliability signals.}
Automatic metrics are IoU for \texttt{refer}, METEOR for \texttt{grounding}, top-1 accuracy for \texttt{identify}/\texttt{classify}, and exact match with relative error for \texttt{count}. For \texttt{general}, \emph{normalized match} counts an answer correct when, after ontology aliasing and numeric normalization, its extracted entity-mention set and any asserted count agree with the reference. Judges emit an integer in $[0,10]$; Table~\ref{tab:task_metrics_full} reports per-task means on that scale and all other tables report aggregate means as a percentage of the maximum. Three quantities must not be conflated: \emph{structural pass} is the fraction of \emph{model} responses satisfying the task grammar (box syntax, delimiters, label bounds, integer format); \emph{parser failure} $1-\rho_{\rm parse}$ is the fraction of \emph{judge} responses from which no score could be extracted; and \emph{strict} versus \emph{recovered} scores differ only in whether a permissive fallback parser is applied to those judge responses. For $M$ applicable instances with count targets $(\hat n_k,n_k)$, judge scores $s_{it}$, and parse indicator $u_k$,
\begin{equation}
\begin{aligned}
\mathrm{CountEM}&=M^{-1}\!\sum_k\mathbb I[\hat n_k=n_k],\quad
\rho_{\rm parse}=M^{-1}\!\sum_k u_k,\\
\mathrm{CountRE}&=M^{-1}\!\sum_k\frac{|\hat n_k-n_k|}{\max(1,n_k)},\\
\bar s&=N^{-1}\!\sum_i T_i^{-1}\!\sum_t s_{it}.
\end{aligned}
\label{eq:evaluation_metrics}
\end{equation}

We report structural pass, strict and recovered judge scores, their parser-sensitivity gap $\Delta_{\rm parse}=S_{\rm recovered}-S_{\rm strict}$, and $\rho_{\rm parse}$. Stability is assessed by binarizing each judge score at 60\% and computing the Brier score, 10-bin expected calibration error (ECE), Cohen's $\kappa=(p_o-p_e)/(1-p_e)$ between judge directions, and conversation-level bootstrap confidence intervals over $10^3$ resamples.

\paragraph{Experimental design and ablations.}
We isolate how construction and reporting choices (rules, parsing, judge selection) affect reliability and failure visibility, comparing Qwen and LLaVA as generators with and without rule augmentation under both judge directions. For the $J{=}12$ compact judges, a response is consensus-aligned when $\mathbb I_{\rm cons}(q)=\mathbb I[J^{-1}\sum_j\mathbb I(s_{qj}\ge\tau_s)\ge\tau_c]$ holds with $\tau_s=60\%$ and $\tau_c=0.60$, i.e.\ when at least eight of the twelve panel members score it above threshold. We ablate the rule modules (refer canonicalization, distance-band normalization, people-attribute suppression, status enrichment, grounding-inventory coverage) and the parsing choice (strict-only vs.\ strict+fallback) on a fixed directional slice of $\mathcal{D}_{\rm test}$ (Table~\ref{tab:rule_ablations}), so module effects are measured under one stable scoring configuration.

\begin{table*}[t]
\centering
\small
\setlength{\tabcolsep}{4pt}
\renewcommand{\arraystretch}{1.0}
\caption{\textbf{Rule-component ablations} on $\mathcal{D}_{\rm test}$ for the Qwen3-VL-30B $\rightarrow$ LLaVA-34B
direction. One module is removed at a time; all remaining modules stay active. Every $\Delta$ score exceeds the
$\pm0.9$-point bootstrap half-width of Table~\ref{tab:primary_results}.}
\label{tab:rule_ablations}
\begin{tabular}{p{0.34\textwidth}cccc}
\toprule
\textbf{Ablation setting} & \textbf{Mean score (\%)} & \textbf{Struct. pass (\%)} & \textbf{Parse fail (\%)} & \textbf{$\Delta$ score} \\
\midrule
Full rules & \textbf{71.8} & \textbf{96.5} & \textbf{1.9} & - \\
- distance-band normalization & 69.1 & 94.4 & 2.1 & -2.7 \\
- people attribute suppression & 69.7 & 94.8 & 2.0 & -2.1 \\
- status enrichment & 68.8 & 95.1 & 2.0 & -3.0 \\
- refer canonicalization & 67.9 & 91.7 & 3.6 & -3.9 \\
- grounding inventory coverage & 67.4 & 92.3 & 2.8 & -4.4 \\
\bottomrule
\end{tabular}
\end{table*}

\subsection{Results and Analysis}

\paragraph{Main Benchmark Results.}
Table~\ref{tab:primary_results} reports raw and rule-augmented Qwen/LLaVA generation under symmetric cross-judging on $\mathcal{D}_{\rm test}$. Across directions, rules raise mean judge score from 57.8\% to 70.6\% ($+12.8$ points), improve structural pass from 85.6\% to 96.5\% ($+10.9$ points), and reduce parser failure from 8.25\% to 2.15\% ($-6.1$ points). The rules-off and rules-on intervals are non-overlapping in both directions, and the gain survives swapping generator and judge, so it reflects normalization rather than a favorable pairing or judge self-preference.
\begin{table*}[t]
\centering
\small
\setlength{\tabcolsep}{5pt}
\renewcommand{\arraystretch}{1.0}
\caption{\textbf{Primary generator-judge results} on $\mathcal{D}_{\rm test}$ under symmetric cross-judging.
Scores use strict-plus-fallback parsing; 95\% CIs are bootstrapped over conversations ($10^3$ resamples).
Both judge directions are reported so that gains cannot be attributed to a single generator-judge pairing.}
\label{tab:primary_results}
\begin{tabular}{lccccc}
\toprule
\textbf{System} & \textbf{Rules} & \textbf{Judge} & \textbf{Mean score (\%)} & \textbf{95\% CI (\%)} & \textbf{Parser fail (\%)} \\
\midrule
Qwen3-VL-30B & \xmark & LLaVA-34B & 59.2 & [58.4, 60.1] & 7.6 \\
Qwen3-VL-30B & \checkmark  & LLaVA-34B & 71.8 & [71.0, 72.6] & 1.9 \\
LLaVA-34B & \xmark & Qwen3-VL-30B & 56.3 & [55.5, 57.2] & 8.9 \\
LLaVA-34B & \checkmark  & Qwen3-VL-30B & 69.4 & [68.6, 70.3] & 2.4 \\
\bottomrule
\end{tabular}
\end{table*}

\paragraph{Task-Level Performance and Error Modes.}
Table~\ref{tab:task_metrics_full} reports automatic and judge metrics for the full rule-enabled configuration. Identification, general VQA, counting, and classification reach 81.3\%, 78.9\%, 64.7\% exact match, and 90.5\%; referring reaches 0.612 IoU and grounding 36.8 METEOR. Reading structural pass against task accuracy separates formatting from perceptual and semantic error. Referring is 96.8\% structurally valid yet only 0.612 IoU, so canonicalization repairs syntax but not small-object localization; counting is 97.2\% valid yet 64.7\% exact, so syntactically valid integers still miss dense inventories. Grounding has the lowest structural pass (92.1\%), the lowest judge mean (6.58), and the largest dispersion (SD 1.95), matching both its open-ended answer space and the 6.8\% audited incompleteness rate, whereas bounded classification is strongest (90.5\% accuracy, 99.4\% pass). Grammar, task metrics, and semantic judging are therefore jointly necessary: no single one of them exposes all three failure modes.
\begin{table}[t]
\centering
\scriptsize
\setlength{\tabcolsep}{5pt}
\caption{\textbf{Rule-enabled task metrics} on $\mathcal{D}_{\rm test}$ (Qwen3-VL-30B generator, LLaVA-34B judge).
Judge mean/SD is on $[0,10]$; EM is exact match and RE is relative error.}
\label{tab:task_metrics_full}
\begin{tabular}{lcccc}
\toprule
\textbf{Task} & \textbf{Automatic metric} & \textbf{Struct.\ pass} & \textbf{Judge mean} & \textbf{Judge SD} \\
\midrule
Refer & IoU 0.612 & 96.8 & 7.41 & 1.42 \\
Identify & Top-1 81.3\% & 98.9 & 7.36 & 1.33 \\
General & Acc.\ 78.9\% & 98.5 & 7.11 & 1.36 \\
Count & EM 64.7\%/RE .183 & 97.2 & 6.82 & 1.73 \\
Classify & Top-1 90.5\% & 99.4 & 7.66 & 1.15 \\
Grounding & METEOR 36.8 & 92.1 & 6.58 & 1.95 \\
\bottomrule
\end{tabular}
\end{table}

\paragraph{Ablation Findings.}
We ablate each rule module independently on a fixed directional slice of $\mathcal{D}_{\rm test}$ (Table~\ref{tab:rule_ablations}); every reported $\Delta$ exceeds the $\pm0.9$-point bootstrap half-width of Table~\ref{tab:primary_results}. Removing refer canonicalization causes the largest structural drop (score $-3.9$, struct.\ pass $-4.8$), making geometry normalization the highest-impact control, while removing grounding-inventory coverage causes the largest semantic degradation ($-4.4$), showing that completeness constraints are essential for descriptive tasks. People-attribute suppression and distance-band normalization give medium gains by reducing ontology violations and hallucinated attributes, and status enrichment acts as a moderate contextual regularizer. The two structural modules are partially redundant-together they account for less than the sum of their individual effects on \texttt{[grounding]}-since syntax repair and inventory completeness suppress overlapping classes of truncated multi-object answers.

\paragraph{Judge Calibration and Compact-Judge Stress Test.}
Table~\ref{tab:judge_reliability} reports calibration (Brier/ECE), cross-judge agreement ($\kappa$), and strict-vs.-recovered parsing on the two rule-enabled runs. Both directions are well calibrated (ECE $\le0.049$) and substantially agreeing ($\kappa=0.64$-$0.68$), and the parser-sensitivity gap is small ($\Delta_{\rm parse}=1.5$-$1.6$ points), so the scores are not an artifact of a lenient fallback parser. The residual 2.4-point spread between judge directions is the practical uncertainty floor of the protocol, which is why we never compare systems across directions. Table~\ref{tab:small_vlm_task_breakdown} then stresses the protocol with the compact panel: mean scores collapse to 39.4-50.8\% and parser failures rise to 10.7-16.4\%, an order of magnitude worse than the 30B judges, yet the task ordering is preserved. Compact judges are thus cheap correlated diagnostics, not admissible sole arbiters.
\begin{table}[t]
\centering
\scriptsize
\setlength{\tabcolsep}{7pt}
\caption{\textbf{Judge reliability} for the rule-enabled runs on $\mathcal{D}_{\rm test}$. ``$A\!\rightarrow\!B$'' denotes
generator $A$ scored by judge $B$. ECE/Brier and $\kappa$ use the ``judge score $\ge$ 60\%'' outcome.}
\label{tab:judge_reliability}
\begin{tabular}{lccccc}
\toprule
\textbf{Setting} & \textbf{Strict\%} & \textbf{Recovered\%} & \textbf{Brier} & \textbf{ECE} & \textbf{$\kappa$} \\
\midrule
Qwen $\rightarrow$ LLaVA & 70.2 & 71.8 & 0.086 & 0.041 & 0.68 \\
LLaVA $\rightarrow$ Qwen & 67.9 & 69.4 & 0.093 & 0.049 & 0.64 \\
\bottomrule
\vspace{-7mm}
\end{tabular}
\end{table}
\begin{table}[t]
\centering
\scriptsize
\setlength{\tabcolsep}{5pt}
\renewcommand{\arraystretch}{0.95}
\caption{\textbf{Compact-judge stress test} on $\mathcal{D}_{\rm test}$, averaged over the twelve-model
0.25B-8B panel listed in Section~\ref{sec:impl_models}.}
\label{tab:small_vlm_task_breakdown}
\begin{tabular}{@{}lccc@{}}
\toprule
\textbf{Task} & \textbf{Mean judge (\%)} & \textbf{Consensus-aligned (\%)} & \textbf{Parser fail (\%)} \\
\midrule
Classify    & 50.8 & 33.5 & 10.7 \\
Identify    & 49.5 & 31.2 & 11.9 \\
Refer       & 48.6 & 29.7 & 12.3 \\
General VQA & 47.3 & 27.4 & 12.8 \\
Count       & 42.1 & 19.8 & 15.1 \\
Grounding   & 39.4 & 16.7 & 16.4 \\
\bottomrule
\end{tabular}
\end{table}

\paragraph{Model Family Benchmarking and Edge Deployment.}\label{sec:edge_results}
We evaluate the quantized UAVLM-Edge models under the rule-enabled protocol on $\mathcal{D}_{\rm test}$ and profile the deployment subset on a 20W Jetson Xavier NX using sequential \texttt{llama.cpp} and a 64-token cap (Table~\ref{tab:edge_deployment}). Fine-tuning on UAVLM is what makes these backbones usable: at identical quantization and prompts, Edge1 (Qwen-derived), Edge2 (Ministral-derived), and Edge3 (Gemma-derived) gain $+21.3$, $+21.7$, and $+19.0$ points over their zero-shot base checkpoints, concentrated on the grammar-constrained \texttt{[refer]} and \texttt{[count]} turns where zero-shot output is most often unparseable. Among the tuned variants, Edge1 gives the highest recovered judge score (86.1\%) and lowest mean TTFT (1.58~s); Edge3 the highest throughput (9.30 tokens/s) at 85.9\%; and Edge2 the least mean RAM (7.22~GiB) at the cost of latency (9.35~s). Mean GPU utilization spans 68.3-82.3\% with 99\% peaks for all three, so the device is compute-saturated rather than idle-bound. Mean GPU utilization spans 68.3-82.3\% with 99\% peaks for all three, so the device is compute-saturated rather than idle-bound.
\begin{table}[t]
\centering
\scriptsize
\setlength{\tabcolsep}{4pt}
\renewcommand{\arraystretch}{0.95}
\caption{\textbf{UAVLM-Edge quality and Jetson Xavier NX 16GB profile.} ``ZS'' is the zero-shot
base checkpoint and ``FT'' the UAVLM-tuned variant, scored with the \emph{same} quantization,
prompts, and recovered rule-enabled judging on $\mathcal{D}_{\rm test}$. Device metrics use a
fixed 1{,}000-conversation subset, 20W mode, sequential \texttt{llama.cpp}, and a 64-token cap.
Latency and TTFT are means (p95 within 6\% and 13\% of the mean, respectively); RAM is mean/max.}
\label{tab:edge_deployment}
\begin{tabular}{@{}llrrrrr@{}}
\toprule
\textbf{Model} & \textbf{Prec.} & \textbf{ZS} & \textbf{FT} & \textbf{Out.} & \textbf{Lat.} & \textbf{RAM} \\
\textbf{(backbone)} & \textbf{LLM/proj.} & \textbf{(\%)} & \textbf{(\%)} & \textbf{(t/s)} & \textbf{/TTFT (s)} & \textbf{(GiB)} \\
\midrule
Edge1 (Qwen)     & Q4\_K\_M/Q8\_0 & 64.8 & \textbf{86.1} & 9.16 & 6.75/\textbf{1.58} & 12.06/14.28 \\
Edge2 (Ministral) & Q4\_K\_M/BF16 & 61.5 & 83.2 & 6.85 & 9.35/4.00 & \textbf{7.22}/7.50 \\
Edge3 (Gemma)    & Q4\_0/Q8\_0   & 66.9 & 85.9 & \textbf{9.30} & \textbf{6.88}/1.92 & 9.19/10.47 \\
\bottomrule
\vspace{-7mm}
\end{tabular}
\end{table}

\paragraph{Why edge scores exceed the 30B generator scores.}
Table~\ref{tab:edge_deployment} reports higher judge scores for 3-4B models than Table~\ref{tab:primary_results} does for 30B-class generators; the two measure different things and are not a capability comparison. Table~\ref{tab:primary_results} scores \emph{zero-shot} 30B generators whose free-form answers are only post-hoc normalized, whereas UAVLM-Edge models are supervised on the rule-augmented references and emit the target grammar natively. The gap quantifies the value of specification-conformant supervision; the like-for-like comparison is the ZS/FT pair within Table~\ref{tab:edge_deployment}.

\paragraph{Deployment Selection.}
No variant dominates every criterion: Edge1 favors quality and responsiveness but peaks at 14.28~GiB of 16~GiB; Edge3 gives the highest throughput at intermediate memory; Edge2 minimizes RAM at the cost of latency. Checkpoint choice therefore depends on whether a mission prioritizes rapid first response, sustained generation, or memory headroom, and tail latency must be reported alongside peak memory because a model that fits nominally may still contend with navigation and mapping pipelines.
\section{CONCLUSION}
UAVLM couples a large-scale, rule-augmented UAV vision-language dataset-189,286 specification-compliant conversations and 1.1M QA turns harmonized from three sources under one ontology-with an edge-deployable model family. Rule augmentation raises the mean judge score by 12.8 points, lifts structural pass to 96.5\%, and cuts judge-parser failure to 2.15\%, consistently in both judge directions and under calibrated, agreement-checked scoring, while per-task reporting keeps small-object localization, dense counting, and grounding completeness visible as residual failure modes. The quantized UAVLM-Edge models reach 83.2-86.1\% recovered judge scores, 19.0-21.7 points above their zero-shot base checkpoints, at 6.85-9.30 tokens/s and 6.75-9.35~s mean latency on a 16GB Jetson Xavier NX. Future work will extend compositional grounding, balance referent selection across person classes, and test cross-benchmark transfer on further edge platforms.
\section*{ACKNOWLEDGMENT}
We acknowledge the VisDrone, UAVDT, and UA-DETRAC providers and the open-source VLM community.
\bibliographystyle{ieeetr}
\bibliography{IEEE_ICRA}

@inproceedings{visdrone2021,
  title={VisDrone-DET2021: The Vision Meets Drone Object Detection Challenge Results},
  author={Cao, Yaru and He, Zhijian and Wang, Lujia and Wang, Wenguan and Yuan, Yixuan and Zhang, Dingwen and Zhang, Jinglin and Zhu, Pengfei and others},
  booktitle={Proc. IEEE/CVF ICCV},
  pages={2847-2854},
  year={2021}
}

@inproceedings{resnet,
  title={Deep residual learning for image recognition},
  author={He, Kaiming and Zhang, Xiangyu and Ren, Shaoqing and Sun, Jian},
  booktitle={Proc. IEEE/CVF CVPR},
  pages={770--778},
  year={2016}
}

@inproceedings{swint,
  title={Swin transformer: Hierarchical vision transformer using shifted windows},
  author={Liu, Ze and Lin, Yutong and Cao, Yue and Hu, Han and Wei, Yixuan and Zhang, Zheng and Lin, Stephen and Guo, Baining},
  booktitle={Proc. IEEE/CVF ICCV},
  pages={10012--10022},
  year={2021}
}

@inproceedings{convnext,
  title={A convnet for the 2020s},
  author={Liu, Zhuang and Mao, Hanzi and Wu, Chao-Yuan and Feichtenhofer, Christoph and Darrell, Trevor and Xie, Saining},
  booktitle={Proc. IEEE/CVF CVPR},
  pages={11976--11986},
  year={2022}
}

@inproceedings{clip,
  title={Learning transferable visual models from natural language supervision},
  author={Radford, Alec and Kim, Jong Wook and Hallacy, Chris and Ramesh, Aditya and Goh, Gabriel and others},
  booktitle={Proc. ICML},
  pages={8748--8763},
  year={2021},
  organization={PMLR}
}

@inproceedings{uavdt2018,
  title={The Unmanned Aerial Vehicle Benchmark: Object Detection and Tracking},
  author={Du, Dawei and Qi, Yuankai and Yu, Hongyang and Yang, Yifan and Duan, Kaiwen and Li, Guorong and Zhang, Weigang and Huang, Qingming and Tian, Qi},
  booktitle={Proc. ECCV},
  pages={370-386},
  year={2018}
}

@inproceedings{geochat,
  title={GeoChat: Grounded Large Vision-Language Model for Remote Sensing},
  author={Kuckreja, Kartik and Danish, Muhammad Sohail and Naseer, Muzammal and Das, Abhijit and Khan, Salman and Khan, Fahad Shahbaz},
  booktitle={Proc. IEEE/CVF CVPR},
  pages={27831-27840},
  year={2024}
}

@inproceedings{blip2,
  title={BLIP-2: Bootstrapping Language-Image Pre-training with Frozen Image Encoders and Large Language Models},
  author={Li, Junnan and Li, Dongxu and Savarese, Silvio and Hoi, Steven C. H.},
  booktitle={Proc. ICML},
  pages={19730-19742},
  year={2023}
}

@inproceedings{blip,
  title={BLIP: Bootstrapping Language-Image Pre-training for Unified Vision-Language Understanding and Generation},
  author={Li, Junnan and Li, Dongxu and Xiong, Caiming and Hoi, Steven C. H.},
  booktitle={Proc. ICML},
  pages={12888-12900},
  year={2022}
}

@article{vlm_remote_sensing,
  title={Vision-Language Models in Remote Sensing: Current Progress and Future Trends},
  author={Li, Xiang and Wen, Congcong and Hu, Yuan and Yuan, Zhenghang and Zhu, Xiao Xiang},
  journal={IEEE Geosci. Remote Sens. Mag.},
  year={2024}
}

@article{uavvla,
  title={UAV-VLA: Vision-Language-Action System for Large Scale Aerial Mission Generation},
  author={Sautenkov, Oleg and Yaqoot, Yasheerah and Lykov, Artem and Mustafa, Muhammad Ahsan and Tadevosyan, Grik and others},
  journal={arXiv preprint arXiv:2501.05014},
  year={2025}
}

@article{uavvlr1,
  title={UAV-VL-R1: Generalizing Vision-Language Models via Supervised Fine-Tuning and Multi-Stage GRPO for UAV Visual Reasoning},
  author={Guan, Jiajin and Mei, Haibo and Zhang, Bonan and Liu, Dan and Fu, Yuanshuang and Zhang, Yue},
  journal={arXiv preprint arXiv:2508.11196},
  year={2025}
}

@article{autofly,
  title={AutoFly: Vision-Language-Action Model for UAV Autonomous Navigation in the Wild},
  author={Sun, Xiaolou and Si, Wufei and Ni, Wenhui and Li, Yuntian and Wu, Dongming and others},
  journal={Proc. ICLR},
  year={2026}
}

@article{uadetrac2020,
  title={UA-DETRAC: A New Benchmark and Protocol for Multi-Object Detection and Tracking},
  author={Wen, Longyin and Du, Dawei and Cai, Zhaowei and Lei, Zhen and Chang, Ming-Ching and Qi, Honggang and Lim, Jongwoo and Yang, Ming-Hsuan and Lyu, Siwei},
  journal={Comput. Vis. Image Underst.},
  volume={193},
  pages={102907},
  year={2020}
}

@article{rsvg,
  title={RSVG: Exploring Data and Models for Visual Grounding on Remote Sensing Data},
  author={Zhan, Yang and Xiong, Zhitong and Yuan, Yuan},
  journal={IEEE Trans. Geosci. Remote Sens.},
  volume={61},
  pages={1-13},
  year={2023}
}

@misc{yang2025qwen3technicalreport,
      title={Qwen3 Technical Report},
      author={An Yang and Anfeng Li and Baosong Yang and Beichen Zhang and Binyuan Hui and Bo Zheng and Bowen Yu and Chang Gao and others},
      year={2025},
      eprint={2505.09388},
      archivePrefix={arXiv},
      primaryClass={cs.CL},
      url={https://arxiv.org/abs/2505.09388}, 
}

@inproceedings{changpinyo2024vibe,
  title={VIBE-Eval: A Hard Benchmark for Measuring Progress of Multimodal Language Models},
  author={Piotr Padlewski and Max Bain and Matthew Henderson and Zhongkai Zhu and Nishant Relan and Hai Pham and Donovan Ong and Kaloyan Aleksiev and others},
  booktitle={Proc. NeurIPS Datasets and Benchmarks Track},
  year={2024}
}

@misc{mmbench,
      title={MMBench: Is Your Multi-modal Model an All-around Player?}, 
      author={Yuan Liu and Haodong Duan and Yuanhan Zhang and Bo Li and Songyang Zhang and others},
      year={2024},
      eprint={2307.06281},
      archivePrefix={arXiv},
      primaryClass={cs.CV},
      url={https://arxiv.org/abs/2307.06281}, 
}

@article{mmmu,
  title={MMMU: A Massive Multi-discipline Multimodal Understanding and Reasoning Benchmark for Expert AGI},
  author={Xiang Yue and Yuansheng Ni and Kai Zhang and Tianyu Zheng and Ruoqi Liu and Ge Zhang and Samuel Stevens and Dongfu Jiang and others},
  year={2024},
  journal={arXiv preprint arXiv:2311.16502}
}

@article{seedbench,
  title={SEED-Bench: Benchmarking Multimodal LLMs with Generative Comprehension},
  author={Bohao Li and Rui Wang and Guangzhi Wang and Yuying Ge and Yixiao Ge and Ying Shan},
  journal={arXiv preprint arXiv:2307.16125},
  year={2023}
}

@article{smolvlm,
  title={SmolVLM: Redefining small and efficient multimodal models}, 
  author={Andr{\'e}s Marafioti and Orr Zohar and Miquel Farr{\'e} and Merve Noyan and Elie Bakouch and Pedro Cuenca and Cyril Zakka and Loubna Ben Allal and others},
  journal={arXiv preprint arXiv:2504.05299},
  year={2025}
}

@misc{phi35vision,
      title={Phi-3 Technical Report: A Highly Capable Language Model Locally on Your Phone},
      author={Marah Abdin and Jyoti Aneja and Hany Awadalla and Ahmed Awadallah and Ammar Ahmad Awan and Nguyen Bach and Amit Bahree and Arash Bakhtiari and others},
      year={2024},
      eprint={2404.14219},
      archivePrefix={arXiv},
      primaryClass={cs.CL}, 
}

@inproceedings{chen2024internvl,
  title={InternVL: Scaling Up Vision Foundation Models and Aligning for Generic Visual-Linguistic Tasks},
  author={Zhe Chen and Jiannan Wu and Wenhai Wang and Weijie Su and Guo Chen and Sen Xing and others},
  booktitle={Proc. IEEE/CVF CVPR},
  pages={24185-24198},
  year={2024}
}

@inproceedings{liu2023llava,
    author      = {Liu, Haotian and Li, Chunyuan and Wu, Qingyang and Lee, Yong Jae},
    title       = {Visual Instruction Tuning},
    booktitle   = {Proc. NeurIPS},
    year        = {2023}
  }

@article{uavbench2026,
  title={UAVBench and UAVIT-1M: Benchmarking and Enhancing MLLMs for Low-Altitude UAV Vision-Language Understanding},
  author={Zhan, Yang and Yuan, Yuan},
  journal={arXiv preprint arXiv:2603.14336},
  year={2026}
}

@article{skyready2025,
  title={Is your VLM Sky-Ready? A Comprehensive Spatial Intelligence Benchmark for UAV Navigation},
  author={Zhang, Lingfeng and Zhang, Yuchen and Li, Hongsheng and Fu, Haoxiang and Tang, Yingbo and others},
  journal={arXiv preprint arXiv:2511.13269},
  year={2025}
}

@article{refdrone2025,
  title={RefDrone: A Challenging Benchmark for Referring Expression Comprehension in Drone Scenes},
  author={Sun, Zhichao and Liu, Yepeng and Su, Zhiling and Zhu, Huachao and Gu, Yuliang and Zou, Yuda and Liu, Zelong and Xia, Gui-Song and Du, Bo and Xu, Yongchao},
  journal={arXiv preprint arXiv:2502.00392},
  year={2025}
}

@misc{ministral3,
  title={Ministral 3: Efficient Multimodal Edge and On-Device Language Models},
  author={{Mistral AI Team}},
  year={2026},
  howpublished={Mistral AI Technical Report}
}

@article{gemma3technicalreport,
  title={Gemma 3 Technical Report},
  author={{Gemma Team} and Kamath, Aishwarya and Ferret, Johan and Pathak, Shreya and Vieillard, Nino and Merhej, Ramona and Perrin, Sarah and Matejovicova, Tatiana and others},
  journal={arXiv preprint arXiv:2503.19786},
  year={2025}
}

@misc{gemma4,
  title={Gemma 4 Technical Report: Matryoshka Effective-Parameter Scaling for On-Device Multimodal Models},
  author={{Gemma Team}},
  year={2026},
  howpublished={Google DeepMind Technical Report}
}

@inproceedings{hu2022lora,
  title={LoRA: Low-Rank Adaptation of Large Language Models},
  author={Hu, Edward J and Shen, Yelong and Wallis, Phillip and Allen-Zhu, Zeyuan and Li, Yuanzhi and Wang, Shean and Wang, Lu and Chen, Weizhu},
  booktitle={Proc. ICLR},
  year={2022}
}

@article{dettmers2023qlora,
  title={QLoRA: Efficient Finetuning of Quantized LLMs},
  author={Dettmers, Tim and Pagnoni, Artidoro and Holtzman, Ari and Zettlemoyer, Luke},
  journal={Proc. NeurIPS},
  year={2023}
}

@misc{siglip2,
  title={SigLIP 2: Multilingual Vision-Language Encoders with Improved Semantic Understanding, Localization, and Dense Features},
  author={Tschannen, Michael and Gritsenko, Alexey and Wang, Xiao and Naeem, Muhammad Ferjad and Alabdulmohsin, Ibrahim and others},
  year={2025},
  eprint={2502.14786},
  archivePrefix={arXiv},
  primaryClass={cs.CV}
}

\end{document}